# Insuring Agentic AI: Delegated Authority, Commercial Liability and Residual Financial Risk

**Mohammad Saleh Torkestani**
**University of Exeter, UK**
**Email: m.torkestani@exeter.ac.uk**

**Taha Mansouri**
**University of Salford, UK**
**Email: T.Mansouri@salford.ac.uk**

## Abstract

A manufacturer whose purchasing agent exceeds its authority may have to pay the supplier in full. Even if the parties agree that the software malfunctioned, what loss has the manufacturer suffered, and which part has it insured? This article argues that the appropriate unit of analysis is each head of loss arising from a delegated act. Drawing on English commercial law, selected European and North American comparisons and public insurance documents, it traces the consequences of an automated decision from the counterparty’s entitlement through to the allocation of any recovery. Two otherwise identical orders illustrate the stakes. Under one trading agreement an internal approval failure leaves the buyer bound, while under another the supplier must await a second signature. Under a hypothetical endorsement the difference in indemnity is £264,000, although the records of execution are identical. Further examples in recruitment and customer service show how a change in the timing of human intervention or in a customer’s pre-existing rights alters the analysis. For firms negotiating cover, the practical question is whether the proposed wording responds to the obligation the firm is about to assume. A comparison of claims files under different trading agreements offers a way of testing how often this distinction matters in practice.

**Keywords:** Agentic AI, liability insurance, automated contracting, pure economic loss, delegation, risk allocation

## 1 Introduction

A supplier delivers precisely what its customer ordered. The goods conform to specification, the quantity is right and the order came from the account the parties have used for years. Only when the invoice arrives does the manufacturer discover that its purchasing agent committed £800,000 without the approval required for expenditure above £50,000.

The manufacturer calls the expenditure unauthorised. The supplier asks to be paid.

Suppose instead that the same agent, using the same credentials, transfers £800,000 against an invoice that the manufacturer has already paid. The risk manager might describe both incidents in identical terms, yet a lawyer instructed to recover the money would begin in quite different places. In the first case the manufacturer has goods of some value and may owe the price. In the second it has paid twice for the same performance. An underwriter who asks how much the agent can spend has learnt rather little about the amount at risk.

Delegation gives this familiar problem a particular urgency. A single procurement service can interpret an inventory report, select a supplier, make an offer and initiate settlement before anyone who knows the trading agreement has reason to inspect the order. A change of permission can turn yesterday’s recommendation into tomorrow’s commitment [1–3]. The question pursued here is how much of the resulting loss the deploying firm bears once its obligations to others, its insurance and its rights against suppliers have been taken into account.

Much turns on the point at which the inquiry begins. Starting with the fault directs attention towards the actor who could have prevented it. Starting with the supplier’s demand directs attention towards the bargain the parties made. Both inquiries matter, but the second explains why the manufacturer is being asked to part with £800,000. That, in turn, is what makes it possible to ask whether the demand falls within a promise to indemnify.

The central argument of this article is that each head of loss arising from the delegated act requires its own legal and financial account. A single incident may generate a debt to one party, a claim for damages against another and expenditure which the firm has every commercial reason to incur but which nobody has promised to reimburse. Grouping all three under the heading of AI liability obscures the very distinctions on which recovery turns.

Section 5 puts a figure on the cost of overlooking one such distinction. Where the supplier’s right to rely on the order depends on a term missing from the execution record, even the best single valuation based on that record must miss the hypothetical indemnity by at least £132,000 in one of two cases. The figure follows from the terms chosen for the example. Whether obtaining the missing agreement improves professional assessments in practice is a different question, for which Section 8 proposes a test.

# 2 Delegation, harm and insurance

## 2.1 The several meanings of authority

For present purposes, an agentic system selects and sequences actions in pursuit of a delegated objective and can affect an external process through tools or communications [2, 3]. The useful distinction is between the acts a firm entrusts to the system. Drafting an order for a buyer to consider is decision support. Sending it once the buyer approves that particular order is an exercise of conditional authority. Choosing the supplier and sending the order under standing permissions amounts to operational autonomy. The same installation may do all three in the course of a morning.

What, then, has the business authorised? Possession of a valid credential answers a question about technical access, while a purchasing mandate sets the limits within which the firm expects that access to be used. The supplier has a different concern – whether it is entitled to rely on a message from the account. That concern is governed by the parties’ dealings, their agreement and the applicable law. Calling the software an agent is convenient shorthand for a computational function and leaves the legal attribution of its acts open.

The distinction also helps locate the present inquiry within the debate about responsibility for AI harm. Soyer and Tettenborn distinguish personal injury from dignitary and other losses in assessing the case for reform [4]. In a clinical setting, Iong asks how professional and institutional responsibility can remain identifiable as functions pass from clinicians to autonomous systems [5]. Both questions look outward to the person who may need a remedy. In the purchasing example, the party with the strongest claim to performance may be the supplier who has done everything right. Making the manufacturer’s duty to pay clearer would protect that supplier and leave the buyer’s predicament intact.

## 2.2 Prevention, compensation and measurement

Landini’s account of prevention and compensation gives information about earlier machine failures a prominent place [6]. For Faure and Li, the seriousness of the harm and the prospect of insolvency bear on the case for compulsory financial security [7]. Their subsequent treatment of insurability brings out the ambivalence of information generated by regulation. Better evidence can help an insurer assess a risk, even as legal change, adverse selection and incentives complicate the task [8]. Wang’s treatment of causation, disclosure and private governance places these questions within English insurance law [9]. Consider a register of repeated failures to obtain approval. The register that helps a firm remedy the fault may also be its most revealing record of what it knew when it sought renewal.

The more recent working papers differ over what, precisely, ought to be insured. Zhu proposes coordinating cyber, professional, product, warranty and affirmative AI protection, and models the dependence of exposure on autonomy and governance [10, 11]. Xu and colleagues take the customer task and the record of its execution as the starting point for assigning economic consequences [12]. Kubiak goes further, proposing limited legal capacity tied to technical constraints and insurance [13]. These are proposals for the design of institutions and contracts. Section 6 considers the narrower promises for which there is documentary evidence in the market.

Xu and colleagues offer the closest comparison [12]. An execution record can reveal precisely how far a payment exceeded a configured ceiling while leaving open whether it discharged an existing debt, repeated an earlier payment or completed an unwanted bargain. A system that links the task to the operative trading agreement and the subsequent claim could capture all three possibilities. The interesting question for underwriting is which facts such a record would have to contain.

## 2.3 When intervention still matters

The evidential value of a signature depends on what the signatory could reasonably have done. Research on automation bias gives reason to question the ease with which a recorded approval is equated with independent judgment [14]. Access to the underlying material presents a further difficulty. In a study of twelve participants exercising information rights with German household insurers, Jakobi and colleagues drew attention to the practical obstacles between the existence of information and its effective use [15]. The corresponding question for a purchaser of screening software is what evidence lies behind the vendor’s claims of validity and fairness [16].

A recruiter who sees the reasons for a proposed rejection and can return the applicant to the shortlist before it closes can still change the outcome. A manager examining aggregate rejection rates three months later may be better placed to detect a recurring problem, but by then the employer may have filled the post. Both activities count as oversight. Only the first gives the applicant a chance of intervention in time for this competition.

The cause of an error also matters to an insurer. AgentDojo experiments illustrate how instructions encountered in external material can redirect a tool-using system [17]. The distinction between a manipulated payment instruction and an ordinary processing mistake becomes important where a policy expressly requires fraud. At portfolio level, reliance on common systems creates a further concern about the number of businesses exposed to the same failure [18]. The paired examples below isolate these questions by holding the outward act constant wherever possible.

# 3 Research design

## 3.1 Materials and selection

The study combines doctrinal reasoning, purposive document analysis and paired hypothetical cases. The cut-off is December 2026. England and Wales supplies the primary private-law framework. Great Britain is the relevant territory for the employment provisions considered. EU law, German private law and selected US federal, California and New York rules serve as comparisons where changing the rule could change the analysis. Singapore and British Columbia supply judicial or tribunal analogies only.

Targeted searches supplemented the seed set through publisher sites, DOI records, PubMed, ACL Anthology, SinceDirect, NeurIPS, arXiv, SSRN, official legislation, courts, regulators and insurance providers. Search strings combined “agentic AI” or “electronic agent” with “insurance”, “contract formation”, “mistake”, “direct transaction loss” or “underwriting”. Additional searches used “action for price”, “algorithmic hiring”, “automated decisions”, “technology professional indemnity”, “funds transfer fraud” and named products with “wording”, “exclusions” and “availability”.

## 3.2 Rules of inference

The legal analysis gives priority to legislation in force at the material date and to the reasoning of the court that decided the issue. An interlocutory order matters for what it allowed a claimant to argue, a distinction of particular importance to the discussion of recruitment vendors below. Where the available material consisted of a judicial summary, abstract or extract, the account is confined to the point reported there. The examples assume good faith unless the facts specify otherwise.

The insurance documents were chosen to compare different ways of defining the insured event. Inclusion required an identifiable provider and a public description specific enough to connect an event or a head of loss with a particular product. The comparison covers the intended buyer, the territory, the apparent trigger, the expenditure in question and any disclosed restrictions. A specimen clause, an insurer’s summary and a buyer’s report of a placement can illuminate the same transaction from different angles. Counting them as three sales would plainly be misleading. The two commercial contract documents are considered separately.

Each comparison begins with the claim one party could make against another. Each pair of scenarios varies one fact relevant to the remedy or the insurance clause and traces the consequences for each payment. An express restriction can dispose of a proposed route to recovery, whereas silence in a product description leaves the issue open. That distinction matters especially for policies sold on bespoke terms. The document analysis represents a single reading, without independent duplicate coding or access to insurers’ claims decisions.

# 4 From external obligation to financial exposure

## 4.1 Formation, performance and payment

The difficulty with the unsigned order lies less in the use of a machine than in the content of the bargain. The Law Commission’s advice on smart legal contracts explains how ordinary English contract principles can accommodate automated performance [19]. In Software Solutions Partners the judge considered how electronic offer and acceptance might operate on an insurance platform, although the tax question before the court gave that discussion a deliberately limited role [20]. The Singapore Court of Appeal went further in Quoine, recognising the possibility of a contract concluded through algorithmic trading without contemporaneous human examination of its precise terms [21]. The programs in Quoine were deterministic. For the manufacturer, the outstanding question is what the supplier was entitled to infer when a generative system sent an order in excess of a restriction known only to the buyer.

The answer matters because the seller has a choice of remedies only within the limits laid down by law. Where the conditions of section 49 of the Sale of Goods Act 1979 are met, the seller may sue for the price. Section 50 deals with damages for non-acceptance [22]. A demand for the price may quite properly be a ‘claim’ that the buyer ought to notify under its policy, yet leave the insurer with a substantial answer to a request for indemnity under a clause confined to compensatory damages. It is easy to overlook that distinction when the question put to the broker is simply whether a supplier’s claim is covered.

Payment brings a third party into the picture. Consent under regulation 67 of the Payment Services Regulations 2017 turns on the arrangement with the payment service provider [23]. The bank may therefore have to examine the agreed means of giving consent even after the buyer and seller have settled their dispute over formation. Consider what happens if the bank reverses the transfer while the seller retains an enforceable right to the price. The buyer has its cash back, but it still owes the money. To credit the refund as a final recovery would understate its exposure.

## 4.2 Fault, contract and recourse

The buyer’s first instinct may be to look to whoever supplied the technology. A claim in English negligence law for pure economic loss, however, calls for close attention to the relationship between the parties, any assumption of responsibility and the purpose for which the duty was undertaken [24, 25]. A consultant engaged to prevent orders exceeding a mandatory ceiling has undertaken to guard against precisely the risk that materialised. A consultant retained to forecast inventory needs has a stronger answer to that particular allegation. The forecast could have been impeccable.

In contract, the specification may resolve much of the argument. A promise to display a warning leaves a decision to the buyer. A promise to block every unsigned order requires the system to prevent dispatch even if the user ignores the warning. Alongside the express terms, section 13 of the Supply of Goods and Services Act 1982 can imply a duty of reasonable care and skill into qualifying contracts [26]. Even a successful claimant must contend with any applicable cap and its exceptions, subject where relevant to statutory controls on reasonableness [27]. If both integrator and platform supplier are liable for the same damage, a claim for contribution may follow [28]. The relevant connection between the firms is their liability for the same damage, however different their roles in the project.

OpenAI’s published business terms illustrate why it is worth reading the entire allocation of risk. The general cap refers to fees paid during the twelve months preceding the event, with exceptions that include indemnification obligations [58]. The scope of the indemnity then becomes critical. A promise concerning specified third-party intellectual property claims over an output [59] would be of little assistance to the purchaser whose complaint is that the order was too large. Where the platform provider contracted with the model supplier, the purchaser must also identify the instrument under which it claims a direct right against that supplier.k

## 4.3 Duties to individuals

A recruitment policy can expose the employer to a claim well before the dispute with its software supplier is resolved. Section 39 of the Equality Act 2010 reaches the arrangements by which an employer decides whom to recruit. Under section 19 an apparently neutral criterion may place people sharing a protected characteristic, and the applicant in question, at a particular disadvantage. The employer then has the opportunity to justify it as a proportionate means of achieving a legitimate aim [29]. An observed disparity is the beginning of that inquiry.

For decisions within the amended UK GDPR regime from 5 February 2026, the sequence of events matters. Was there meaningful human involvement in taking a decision with legal or similarly significant effects? Did the processing involve special-category data? Where the safeguards apply, the individual’s opportunities to obtain information, make representations, secure human intervention and contest the outcome are material even where the automation itself is lawful [30-32].

The data protection inquiry starts earlier still if the proposed processing is likely to present a high risk, since article 35 calls for an impact assessment before processing [34]. If an individual later claims compensation, article 82 distinguishes the controller’s position from that of a processor who breaches duties specific to processors or departs from lawful instructions. Recourse among responsible parties comes into play once responsibility and damage have been assessed [33].

For a consumer acting on advice, the first place to look is the service contract. Under sections 49 and 50 of the Consumer Rights Act 2015, reasonable care and skill and information on which the consumer acts can bear directly on the trader’s obligations [35]. The Competition and Markets Authority addresses the responsibilities of businesses using customer-facing agents [36], and misleading conduct can also attract scrutiny under the statutory regime [37]. The cost of keeping a promise, compensation for reliance and the expense of regulatory proceedings belong in separate accounts.

## 4.4 Comparative boundaries

Table 1 selects rules that would change the conduct of an investigation. In a cross-border dispute the first task remains to identify the parties, the applicable agreements, the place of harm and any mandatory rules that govern the transaction.

**Table 1. Legal questions that change across jurisdictions**

| Issue | England and Wales | European Union and Germany | United States, selected rules |
| --- | --- | --- | --- |
| **Automated action** | Identify the offer, acceptance protocol and grounds for mistake [1, 19–22]. | National private law remains central. German contractual breach and protected-interest tort routes differ under BGB §§280 and 823 [47]. | California allows formation through electronic agents. Sections 1633.9 and 1633.14 distinguish attribution from formation [49, 50]. |
| **Significant screening** | Examine actual involvement and safeguards under arts 22A–D alongside equality duties [29–32]. | GDPR art 22 restricts significant solely automated decisions subject to exceptions. A decisive external score can fall within it [42, 43]. | Federal Title VII disparate impact and New York City’s audit and notice rules for covered tools address different conduct [53, 54]. |
| **Financial protection** | Identify the insured interest and statutory limits on particular indemnities [39–41]. | German VVG §100 addresses third-party liability and defence. Section 103 concerns intentional, unlawful causation [48]. | California §533 addresses wilful acts. New York §3401 concerns property interests and supplies no general liability trigger [51, 52]. |

The dates in the European comparison deserve particular care. By the cut-off the transparency regime in article 50 of the AI Act generally applied, while the amended timetable placed the principal Annex III obligations for qualifying high-risk recruitment systems on 2 December 2027 [44, 45]. An applicant seeking redress in the intervening period still has the GDPR to consider. A similar question of timing arises under the revised Product Liability Directive, which includes software and addresses products placed on the market or put into service after 9 December 2026 [46]. Even where domestic implementation brings the product within scope, an employer seeking its own screening expenses or a buyer claiming for unwanted inventory faces the further difficulty of fitting that loss within the specified categories of damage. Section 5 of the UK Consumer Protection Act 1987 presents a comparable obstacle [38].

The significance of Mobley v Workday lies in what the claimant was allowed to argue. At the pleading stage the court permitted a theory of liability as the employer’s agent against a corporate vendor said to have undertaken functions delegated by employers [55]. Whether the challenged conduct was discriminatory remained a question for the merits. The iTutorGroup settlement, by contrast, arose from enforcement against an employer over allegations of age-based screening [56]. The distinction is useful when identifying potential defendants and the policies each might notify.

# 5 What an execution record cannot establish

## 5.1 The unit of analysis

For an incident $e$, identify the party whose balance sheet is being examined and divide its incremental loss into mutually exclusive heads $h$. For each head record the gross incremental cost $G$, asset value or other mitigation $M$, insurance proceeds $I$ and supplier or other recoveries $C$ that the insured ultimately keeps. All amounts refer to the same valuation date and counterfactual. For an indemnity arrangement, the retained cost is

$$R(e) = \Sigma_{\mathrm{h}} (G_{\mathrm{h}} - M_{\mathrm{h}} - I_{\mathrm{h}} - C_{\mathrm{h}})$$

The point of the identity is to count each amount once. A defence bill paid direct by an insurer can appear on both sides of the account, as cost and as funding, or be left out of both. Once the insurer receives a supplier payment by way of subrogation, crediting the buyer with that sum as well would count the same recovery twice. A right to collect money should remain distinct from cash in hand, particularly where the debtor’s solvency is in doubt. Fixed benefits capable of exceeding the indemnity loss call for a separate entry.

The choice of comparison matters as much as the arithmetic. Ask what proper performance would have cost on the information available at the time. A manufacturer that would have bought the goods in any event may have lost only a price advantage or the cost of financing an earlier purchase. Treating the whole invoice as loss would give the buyer credit for avoiding an expenditure it would willingly have incurred.

## 5.2 A counterexample with the same execution trace

Imagine two manufacturers whose records are identical up to dispatch. Each record T contains the model version, instruction, tool call, submitted order, account, approval state and timestamp. Each shows an unsigned order for £800,000. Only the trading agreement differs. Under agreement A the supplier may accept an order from the registered account irrespective of the buyer’s internal limits. Under agreement B a second signature is a condition of effectiveness. Both suppliers follow the agreed procedure. One accepts and delivers. The other stops. Assume throughout that there is no waiver, subsequent ratification or independent reliance expense.

Give both manufacturers the same hypothetical endorsement. After a £20,000 deductible, it pays 80% of the net loss on an enforceable purchase made without the requisite internal approval. The goods delivered under A can be realised for £450,000. Had the control worked as intended, neither buyer would have placed an order. For the moment put any dispute about valuation aside.

**Table 2. Identical records through dispatch, different outcomes (£000)**

| Agreement | Price owed | Goods value | Net loss | Insurance | Retained |
| --- | --- | --- | --- | --- | --- |
| **A Account sufficient** | 800 | 450 | 350 | 264 | 86 |
| **B Signature required** | 0 | 0 | 0 | 0 | 0 |

Hypothetical clause and figures. For A, $0.80 \times (350 - 20) = 264$. There is no supplier recovery. The model excludes tax, interest and investigation costs.

A claims examiner with access only to T must give the same answer in both cases. Yet the policies, though identical, yield payments £264,000 apart. The decisive term was agreed before the agent ever ran. The term determines whether the buyer has incurred a loss of the kind for which the insurer promised to pay.

The converse is equally revealing. Keep agreement A, the delivery and the resale value, but substitute a clause confined to damages payable for wrongful professional advice to a client. The supplier seeks the price of goods and the buyer advised nobody. The indemnity falls to zero, leaving the buyer to absorb £350,000. A valuation of the trading loss that was accurate to the penny would still leave the insurance question unanswered.

How far wrong can a valuation go? Express the indemnity in thousands of pounds and require a single estimate x. Its errors are $|264 - x|$ and $|x|$. Since the possible payments are 264 apart, at least one error must reach 132. The midpoint attains that bound – an odd recommendation for a claims examiner, since £132,000 is a figure payable under neither agreement. The more useful advice is to report the two conditional figures and ask for the trading agreement.

There is a further implication for anyone deciding which records to obtain. If the probability of A given T is p, the constant forecast that minimises squared error is 264p. Weighting the two squared errors by p and $1 - p$ gives a minimum mean squared error of $264^2 p(1 - p)$, in $(£000)^2$. The contribution of the missing term to forecast error is therefore greatest when the agreements are equally common and falls towards zero as either becomes universal. The practical value of obtaining the agreement also depends on the cost of delay and on what the examiner intends to do with the answer.

## 5.3 Who ultimately keeps the recovery?

Suppose the integrator in A subsequently pays £60,000 for failing to implement the promised block. Who benefits? With priority for the manufacturer against its uninsured loss, the manufacturer keeps the whole recovery and bears £26,000. Give the insurer priority instead and the manufacturer still bears £86,000, while the insurer’s net outlay falls from £264,000 to £204,000. The combined burden is £290,000 either way. These are alternative assumptions about priority, a matter which in practice requires examination of the settlement, the policy, subrogation arrangements and applicable law.

A study confined to insurers’ net payments would register an improvement in the second case alone. From the buyer’s point of view nothing has changed. That divergence matters whenever the commercial case for buying a supplier indemnity rests on a promised reduction in the customer’s own exposure.

## 5.4 Boundary conditions and alternatives

A transaction log may suffice for a fixed payment triggered solely by a recorded control breach. It may also suffice within a portfolio governed by an invariant trading agreement whose terms are already encoded. Conversely, appending a contract to a file may not settle disputes about actual conduct, reliance or loss mitigation. The relevant standard is whether the record captures the facts that vary across the relevant legal and policy conditions.

The objection that this is an old insurance problem is well founded. Classification of debt, damages and direct loss predates AI. Delegation changes where the missing information sits and how quickly errors can accumulate. One service may rank, offer, order and settle under different legal arrangements before a reviewer sees the first exception. The appropriate response is to link each consequential tool call to the operative external terms and the relevant type of loss, while preserving familiar legal distinctions.

# 6 Insurable interests and the scope of available cover

## 6.1 Whose interest is at risk?

The buyer has its own expenditure at stake, the consultant faces a possible professional claim and the platform supplier may owe damages to its client. Each has an economic interest in a different consequence of the same event, irrespective of who owns the underlying model. English law treats insurable interest differently across classes of insurance, as the Law Commission’s reform work illustrates [39]. Identifying the interest leaves three further questions. Was the risk fortuitous at inception? Can an insurer price it sustainably? What promise appears in the contract ultimately made?

For a non-consumer policyholder, the point at which advice becomes execution deserves attention in the fair presentation of the risk at placement or renewal [40]. Whether a change during the term requires notification depends on the contract and applicable law. The distinction between defence expense and the underlying liability is equally important. A firm negotiating assistance with a regulatory investigation must still account for the restrictions in FCA GEN 6.1 on insurance against specified financial penalties [41].

Pricing introduces problems of its own. A claims file contains the orders that escaped prevention. To measure how reliably an approval control works, an underwriter also needs the attempts that it blocked. A common model update can alter the exposure of many insureds at once, with the extent of accumulation depending on when each firm adopts the update and which tools it permits the model to use. Even an apparently stable average accuracy rate can conceal a single expensive mistake. A performance guarantee tied to that average could consequently leave the largest individual loss with the business [8-12, 18].

## 6.2 Reading the trigger

The word ‘claim’ does considerable work in these documents. Depending on the wording, a written demand, the institution of proceedings or some other defined event may start the clock. Table 3 distinguishes a specimen wording (W), a policy summary (S), a provider description (P) and a future launch announcement (F). Each row describes a mechanism for transferring risk. To decide an individual case one would need the issued schedule and wording, including endorsements, conditions and exclusions, read under the governing law.

**Table 3. Public evidence on the event and the loss, 17 December 2026**

| Source and buyer | Publicly described route | Question still open |
| --- | --- | --- |
| **Hiscox UK technology PI - S [60]** | Client claims involving AI in technology services. The summary excludes own trading loss and discrimination. | Is the activity declared and does a rectification extension fund an otherwise eligible correction? |
| **Hiscox UK employment practices - W [61]** | Specimen definitions extend to applicants and alleged employment discrimination. Claims-made structure. | Does the issued version retain these definitions, including where an external vendor performed screening? |
| **Coalition UK cyber - P [62]** | Fraudulent instructions, qualifying security failures and specified interruption exposures. | Which insured event occurred if valid credentials executed an internal error? |
| **Coalition enhanced AI - P [63]** | UK, US and eligible Canadian business. AI errors in technology services, certain media and unauthorised usage exposures. | Was the insured providing a technology service to a customer when the error occurred? |
| **Testudo - P [64–66]** | Scheduled generative systems, claims-made third-party cover including output error. UK and US placement entities. A US buyer reports a $5m placement. | Does an action without a harmful communication satisfy the insured definition? Does the local form match the illustration? |
| **Armilla - P [67]** | US and Canadian businesses. Third-party claims involving agent actions. Advertised US$25m aggregate, US$5m per model. | How are related claims and models grouped? Is an internal loss independently insured? |
| **Munich Re aiSure - P [68, 69]** | Custom supplier warranties and enterprise arrangements. Performance thresholds and direct financial consequences can be specified. | Would a single outlier qualify? Obtain the metric, valuation rule, territory and beneficiary. |
| **Relm AI suite - P [70]** | Vendor liability with discrimination carveback, supplementary liability and separate first-party response products. | Which underlying exclusions, attachment conditions and territorial restrictions govern this placement? |
| **Cowbell US - F [71]** | Announced 1 January 2027 start. Describes unrecovered transaction funds following certain control failures. | Does the grant reach a binding purchase where goods of residual value were received? |
| **Redberry SAILL - P [72]** | Scheduled third-party liability for named agent deployments, launched 7 December 2026. Each agent is priced individually, and supplementary cover is described for certain incident costs. | Does an unauthorised purchase that binds the insured give rise to a third-party claim at all? Which jurisdictions, carriers and limits apply, and how are the supplementary costs defined in issued documents? |

PI denotes professional indemnity. W and S are examples of published terms, not confirmation of the form available at renewal. Neither F entry counts as in-force protection at the cut-off.

A buyer’s account adds something that an insurer’s announcement rarely supplies. Crosby reports buying US$5 million of protection following a technical and governance review [66]. That is evidence of a placement. The next question for an enterprise relying on a supplier’s warranty is whose policy was placed. If the insurer promises to reimburse the supplier for its warranty obligations, the customer’s own remedy may be confined to what the supplier agreed to deliver, however substantial the insured limit.

The conclusions are sensitive to which documents one admits. Set aside the future Cowbell launch and the public case for direct transaction cover weakens, while the evidence for liability and tailored performance protection remains. Confine the comparison to the specimen and the summary and the sharpest contrast is between applicant claims and technology services. The specimen alone supports conclusions only about employment practices. Broader conclusions about specialist agent policies depend on the providers’ descriptions, which is why the numerical example in Section 5 uses a clause written expressly for that purpose.

# 7 Three disputes over delegated decisions

## 7.1 Who rejected the applicant?

A qualified applicant returning to work after caring for a relative falls below a screening threshold because the system rewards uninterrupted paid employment. The employer subsequently discovers that women have progressed at a lower rate. In one version of the case the system closes every file below the threshold, leaving staff free to reopen a file only after a complaint. In the other a recruiter considers the applicant’s explanation, examines the underlying material and has authority to disregard the score before deciding. The applicant loses the opportunity in both versions.

Timing matters here. The appeal in the first case gives the applicant a route to challenge a decision already taken. In the second, a recruiter participates in making it. That distinction bears directly on the treatment of the decision under the UK GDPR, while the employer in either case may have to explain why continuity of paid employment was a proportionate criterion for the job [29–32].

The applicant’s advisers will want to know who chose the criterion and what alternatives were considered. The employer, in turn, will want the vendor’s validation evidence and the terms of any promise about its suitability. The procedural ruling in Workday illustrates the importance of the functions a vendor actually performed [55]. The record of individual review and appropriate comparator data merit particular care, subject to a lawful purpose, restricted access and proportionate retention.

On receipt of a written demand the employer should examine its employment practices wording, including the definition of an applicant [61]. The supplier faces a different problem. The technology summary reviewed expressly mentions AI but excludes discrimination [60]. A specialist provision restoring some of that cover could therefore matter more to the vendor than a broad description of technology services [70]. Even if the employer successfully defends the complaint, the cost of repeating the recruitment exercise or redesigning the criterion may remain with the employer or its supplier. Those expenses have to be traced separately from compensation and the cost of defence.

## 7.2 What did the procurement payment discharge?

Return to the £800,000 transfer. Under agreement A the manufacturer has received conforming goods and the transfer discharges the outstanding price. Change just one entry in the accounts payable ledger – the invoice has already been settled. With that change the second transfer discharges nothing. The manufacturer’s immediate concerns are the basis for demanding repayment, the recipient’s solvency and the prospects of recovery through the bank. Even a prompt return of the entire principal can leave financing and investigation costs.

To someone reading the payment log without the invoice history, the two instructions may look identical. A reference to unrecovered transaction funds in an announcement such as Cowbell’s [71] invites questions about the steps taken to retrieve the money. The fraud and security provisions described by Coalition [62] direct attention elsewhere. Here the buyer alleges an internal error in each case. If a manipulated instruction caused the duplicate, however, the insured would have reason to investigate its origin, the contractual definition of fraud and compliance with any verification conditions.

An integrator engaged to prevent duplicate transfers may contend that the buyer disabled the control after acceptance testing. In that dispute the history of configuration changes could be decisive, particularly if the manufacturer can reproduce the rejection that would have occurred under the agreed settings. The supplier who delivered the goods may have little interest in any of this. Its entitlement to the original price arose under the supply contract. The purchaser bears the balance left after repayment, insurance and any recovery from the integrator.

## 7.3 What was the customer entitled to receive?

A customer asks whether leaving a service early will cost anything. The agent says it will cost nothing. The customer leaves and receives a bill for £15,000. Suppose first that the original terms already gave the customer a right to leave free of charge. If the firm has collected the money, paying it back simply corrects an overcharge. The cash movement is real, but measured against proper performance the firm has lost none of the £15,000.

Now suppose the contract provided for the charge and the customer can show that, properly advised, they would have waited until it expired. The effect of the assurance becomes critical. If binding, it may entitle the customer to insist on performance on the revised terms. Otherwise, a claim for reliance loss would require an applicable duty, breach, causation and recoverable damage [24, 35-37]. The firm might be tempted to treat the whole fee as lost income. Yet on the customer’s own account the fee would never have fallen due had the advice been accurate. Equally, the customer must give credit for any refund when seeking compensation for the same loss.

The facts of Moffatt v Air Canada illustrate why the exchange itself deserves preservation. A tribunal in British Columbia held the airline liable for negligent misrepresentation after a passenger relied on its chatbot’s account of a bereavement fare [57]. The useful analogy for an English adviser lies in the evidence of reliance. What did the customer see, which terms were in force and what credible alternative was available?

Suppose the customer also incurred £900 in avoidable third-party switching expenses, which the firm agrees to meet. Here the smaller payment is the clearer instance of incremental loss to the business. The coverage inquiry should begin with the activity insured, the legal basis for the £900 payment and any conditions governing settlement [60, 63, 64]. Merely adding the refund to the switching expenses would give a misleading picture of what the incident cost the firm.

# 8 Implications for contracting and insurance research

## 8.1 Specifying protection before deployment

Before the purchasing agent goes live, the manufacturer and its broker should try to agree on a specimen claim. Is the firm seeking reimbursement for an unwanted purchase that binds it, a mistaken transfer that it has tried to recover or damages owed to somebody harmed by its procurement activity? The first promise needs a rule for valuing goods, the second turns on reconciliation and recovery, and the third requires a claimant with a covered basis of liability. Agreement on a spending limit can easily conceal disagreement on all three.

A useful negotiation would begin by giving the buyer and supplier the same handful of orders to classify independently. If one regards a quotation as an acceptance and the other regards it as an invitation to proceed, the trading terms need attention before the insurer can price the risk. A possible endorsement would require proof of a breach of a pre-existing approval requirement, deduct resale proceeds and exclude a loss attributable solely to subsequent price movements. A buyer could respond by adopting paper restrictions it rarely enforces. Contemporaneous evidence of orders actually stopped would make that response easier to detect.

A countersignature requirement illustrates the difference between improving the software and improving the bargain. An internal prompt may help an agent remember to seek approval. A supplier who agrees to withhold acceptance until a second signature arrives can prevent the buyer becoming bound even when that prompt fails. The commercial price of that safeguard is delay, including the risk of losing legitimate orders while approval is sought.4

## 8.2 Predictions and a feasible empirical design

Whether the distinctions drawn here matter in a portfolio depends in part on how often counterparties vary their terms. Table 4 sets out three predictions and the evidence that would weaken each.

**Table 4. Proposed tests of practical importance**

| Prediction | Comparison and outcome | Evidence against |
| --- | --- | --- |
| **P1 External terms add information.** | Compare forecast errors on the same files with and without the applicable trading agreement. | Supplying the protocol yields no material improvement even when agreements differ and the policy depends on enforceability. |
| **P2 The remedy changes the assessment.** | Hold amount and cause fixed. Vary price, return of money and independently evidenced compensatory loss. Record coverage positions under a fixed form. | The operative forms recognise these payments identically across a representative set of claims. |
| **P3 Control location changes severity.** | Compare matched workflows before and after supplier-enforced approval. Measure net loss per attempted exception, including blocked attempts. | After adjusting for order mix and volume, externally enforced approval provides no reduction in severity. |

In a first study, an independent panel of lawyers and claims practitioners would value files crossing the two trading protocols with the two clauses in Section 5. The panel would record disagreements before reviewers were recruited. Within each combination, reviewers would receive the execution record and policy, those documents plus the operative agreement, or those documents plus an equally long technical annex. The annex controls for the attention that an additional document might attract. Allocation would be random, with agreements balanced within blocks, product names concealed and each underlying case shown only once to any reviewer.

The key comparison is how much disclosure of the agreement reduces absolute forecast error under commitment cover relative to the reduction under damages-only cover. On the argument advanced here, the first reduction should be larger. An improvement of similar size under both forms might instead reflect extra reading time or attention. If reviewers given the technical annex performed just as well, a competing explanation based on technical diagnosis would deserve investigation.

In practice, the best response to an incomplete file may be to ask for the missing document. Reviewers should therefore give an interval, state their confidence and indicate whether they would seek further evidence before being asked for a point valuation. The analysis would report the frequency of deferral, the width of the intervals and how often they include both possible outcomes. A pilot could supply a variance estimate for a preregistered design specifying the minimum useful reduction in error and allowing for repeated observations within reviewer and policy form. Where the panel disagrees, its range of views should remain visible.

A field study would need to begin with attempted orders. Starting with closed claims loses the transactions that the supplier stopped, precisely the observations required to evaluate a countersignature rule. The study would link attempts to incidents and distinguish withdrawals, denials, insurance payments and subrogated recoveries. Because firms often have a particular reason to tighten controls after a costly incident, comparisons with similar workflows should examine trends before the change, its timing and any contemporaneous shift in order volume or composition.

## 8.3 Limits of the comparison

The public record favours firms willing to advertise specialist products in English. Bespoke extensions are particularly difficult to observe, and the sample offers little basis for estimating market share, premium adequacy or the probability of payment. The examples concentrate on the private economic consequences of honest error. Physical injury, public enforcement, insolvency priorities and contested choice of law can each change the allocation, as can the cost of delay or uncertainty over the value of goods.

Timing also limits the argument about missing evidence. A record assembled after delivery may make the transaction much easier to classify, though it may still leave open whether the supplier performed voluntarily or under a contractual duty. A study of underwriting at delegation must take particular care to exclude facts that became known only upon settlement.

Finally, the account of a payment may itself be disputed. Where the parties settle for a lump sum without allocating it, the honest entry is an unallocated sum or a range reflecting the competing characterisations. Choosing the label most favourable to the insured would introduce into the data the very conclusion the study sought to test.

# 9 Conclusion

This article began with a deceptively simple question. When a purchasing agent commits a manufacturer to an £800,000 order without the required approval, what loss has the manufacturer suffered, and which part of it is insured? The answer offered here is that the incident itself yields no single figure. Each head of loss arising from the delegated act has its own legal basis, its own measure and its own route to recovery. Only by tracing each of them separately can the cost the firm ultimately retains be identified.

Three conclusions follow. First, the decisive facts often lie outside the record of execution. In the paired example in Section 5, two manufacturers with identical records receive indemnities £264,000 apart because their trading agreements differ on whether the supplier may rely on an unsigned order. No valuation built on the record alone can avoid an error of at least £132,000 in one of the two cases. That figure is a product of the chosen terms, but the structure of the problem is general. Wherever the counterparty's entitlement turns on a term the system never sees, the trace cannot tell the examiner what the firm owes.

Second, the legal character of a payment determines whether it falls within a promise to indemnify. An action for the price, a claim for damages, the return of a mistaken transfer and a refund correcting an overcharge may involve the same sum of money and yet engage different clauses, or none at all. The disputes in Section 7 show that the timing of human intervention and a customer's pre-existing rights alter the analysis in the same way. Third, the allocation of later recoveries matters as much as their amount. A £60,000 payment from the integrator leaves the manufacturer bearing either £26,000 or £86,000, depending on priority, while the combined burden on insured and insurer remains £290,000.

The public evidence on insurance points in a consistent direction. Cover for third-party claims arising from what an agent did or said is now available, including Redberry's scheduled policy launched in December 2026. Cover for a firm's own loss on a binding but unwanted purchase is far less visible, and the clearest announced example had not taken effect by the cut-off. A firm deploying a purchasing agent should not assume that a policy described as AI liability cover responds to the obligation it is most likely to incur.

The practical lesson is to settle these questions before the agent acquires authority to order. At that stage the manufacturer can still agree a countersignature rule with its suppliers, require its integrator to enforce the spending limit and put a specimen claim to its broker. Each step has a cost, whether in delay, fees or premium. Once the goods arrive, a detailed execution record may explain how the order came to be placed. Only the parties' agreements will determine who pays for it.

# References and primary materials

## Research and scholarship

[1] Herbosch, M. (2025). To err is human: Managing the risks of contracting AI systems. Computer Law & Security Review, 56, 106110. https://doi.org/10.1016/j.clsr.2025.106110

[2] Calvanese, D., et al. (2026). Agentic Business Process Management: A research manifesto. Information Systems, 140, 102738. https://doi.org/10.1016/j.is.2026.102738

[3] Gabison, G. A., & Xian, R. P. (2025). Inherent and emergent liability issues in LLM-based agentic systems: a principal-agent perspective. Proceedings of the 1st Workshop for Research on Agent Language Models (REALM 2025), 109–130. https://doi.org/10.18653/v1/2025.realm-1.9

[4] Soyer, B., & Tettenborn, A. (2022). Artificial intelligence and civil liability—do we need a new regime? International Journal of Law and Information Technology, 30(4), 385–397. https://doi.org/10.1093/ijlit/eaad001

[5] Iong, M. T. (2026). Ethical and legal challenges of partially and fully autonomous AI in healthcare: reinterpreting liability and preserving trust. Bioethics, 40(8), 915–921. https://doi.org/10.1111/bioe.70137

[6] Landini, S. (2020). The insurance perspective on prevention and compensation issues relating to damage caused by machines. Italian Law Journal, 6(1), 137 ff.

[7] Faure, M., & Li, S. (2022). Artificial intelligence and (compulsory) insurance. Journal of European Tort Law, 13(1), 1–24. https://doi.org/10.1515/jetl-2022-0001

[8] Li, S., & Faure, M. G. (2025). The insurability of AI-related risks: implications from the recent legislation in the European Union. The Geneva Papers on Risk and Insurance—Issues and Practice, 50, 524–544. https://doi.org/10.1057/s41288-025-00352-5

[9] Wang, F. (2026). AI and the Evolution of Insurance Law. Oxford University Press. Book and chapter abstracts, particularly ch. 8. https://doi.org/10.1093/law/9780198953586.001.0001

[10] Zhu, Q. (2026a). Insurance of Agentic AI. arXiv 2606.05449. Preprint.

[11] Zhu, Q. (2026b). AI-Native Insurance for Agentic AI: Pricing, Underwriting, and End-to-End Automation. arXiv 2607.13230. Preprint.

[12] Xu, B., Dai, X., Yang, F., & Zhang, K. (2026). When Agent Automation Becomes Profitable: Quantifying and Insuring Autonomous AI Risk through Trace-Economic Underwriting. arXiv 2606.16465. Preprint.

[13] Kubiak, B. (2026). The Verifiable Responsible Agent Framework: Making AI Agents Liable For Their Mistakes. SSRN 6963058. Working paper.

[14] Goddard, K., Roudsari, A., & Wyatt, J. C. (2012). Automation bias: a systematic review of frequency, effect mediators, and mitigators. Journal of the American Medical Informatics Association, 19, 121–127. https://doi.org/10.1136/amiajnl-2011-000089

[15] Jakobi, T., Arslan, S., & Harms, P. (2025). Evaluating GDPR right to information implementation in automated insurance decisions. i-com, 24(1), 145–157. https://doi.org/10.1515/icom-2024-0071

[16] Raghavan, M., Barocas, S., Kleinberg, J., & Levy, K. (2020). Mitigating bias in algorithmic hiring: evaluating claims and practices. ACM FAccT, 469–481. https://doi.org/10.1145/3351095.3372828

[17] Debenedetti, E., et al. (2024). AgentDojo: A dynamic environment to evaluate prompt injection attacks and defenses for LLM agents. NeurIPS 37, Datasets and Benchmarks.

[18] The Geneva Association (2025). Gen AI Risks for Businesses: Exploring the role for insurance. Industry research report.

## English law, UK materials and comparative authority on formation

[19] Law Commission (2021). Smart legal contracts: Advice to Government, Law Com No 401.

[20] R (Software Solutions Partners Ltd) v HM Customs and Excise [2007] EWHC 971 (Admin).

[21] Quoine Pte Ltd v B2C2 Ltd [2020] SGCA(I) 2, [93]–[103]. Singapore Court of Appeal.

[22] Sale of Goods Act 1979, ss 49–50.

[23] Payment Services Regulations 2017, SI 2017/752, reg 67.

[24] Sales, Lord (2022). Pure economic loss in the law of tort. Annual Tort Law Research Group Lecture, 26 September. Extra-judicial commentary.

[25] Manchester Building Society v Grant Thornton UK LLP [2021] UKSC 20. Supreme Court, press summary.

[26] Supply of Goods and Services Act 1982, s 13.

[27] Unfair Contract Terms Act 1977, ss 2, 3 and 11.

[28] Civil Liability (Contribution) Act 1978, s 1.

[29] Equality Act 2010, ss 13, 19, 20 and 39.

[30] Data (Use and Access) Act 2025, s 80. UK GDPR arts 22A–22D.

[31] Data (Use and Access) Act 2025 (Commencement No. 6 and Transitional and Saving Provisions) Regulations 2026, SI 2026/82, regs 2(j) and 5.

[32] Information Commissioner’s Office (2026). Organisations urged to check whether they are making automated decisions. 9 December.

[33] UK GDPR, art 82.

[34] UK GDPR, art 35.

[35] Consumer Rights Act 2015, ss 49–50.

[36] Competition and Markets Authority (2026). Complying with consumer law when using AI agents. Updated 30 October.

[37] Digital Markets, Competition and Consumers Act 2024, s 226.

[38] Consumer Protection Act 1987, s 5.

[39] Law Commission, Insurance contract law – insurable interest (reform project).

[40] Insurance Act 2015, s 3.

[41] Financial Conduct Authority. Handbook, GEN 6.1. Insurance against financial penalties.

## European and North American authorities

[42] Regulation (EU) 2016/679. General Data Protection Regulation, arts 22, 35 and 82.

[43] CJEU, SCHUFA Holding (Scoring), C-634/21, EU:C:2023:957, 7 December 2023. Court press release 186/23.

[44] Regulation (EU) 2024/1689. Consolidated 27 July 2026, arts 6, 26, 50 and 113, Annex III(4).

[45] European Commission (2026). AI Omnibus enters into force. 27 July. Revised timetable.

[46] Directive (EU) 2024/2853 on liability for defective products, arts 2, 4, 6, 9–10 and 22.

[47] Germany. Bürgerliches Gesetzbuch, §§ 280 and 823. Federal Ministry of Justice, English translation.

[48] Germany. Versicherungsvertragsgesetz, §§ 100 and 103. Federal Ministry of Justice, English translation.

[49] California Civil Code § 1633.14. Automated transactions. (2025).

[50] California Civil Code § 1633.9. Attribution and effect. (2025).

[51] California Insurance Code § 533. Wilful acts. (2025).

[52] New York Insurance Law § 3401. Insurable interest in property. New York State Senate.

[53] United States. 42 USC § 2000e-2(k). Disparate impact. Cornell Legal Information Institute.

[54] NYC Department of Consumer and Worker Protection. Automated employment decision tools. Local Law 144 guidance.

[55] Mobley v Workday, Inc., No 3:23-cv-00770-RFL, ECF 80, pp. 7–10 (ND Cal, 12 July 2024). Order on motion to dismiss.

[56] US Equal Employment Opportunity Commission (2023). iTutorGroup to pay $365,000 to settle EEOC discriminatory hiring suit. Settlement announcement.

[57] Moffatt v Air Canada, 2024 BCCRT 149. British Columbia Civil Resolution Tribunal. Decision reproduced by The Sedona Conference.

## Commercial agreements

[58] OpenAI, Services Agreement, cl 14 (limitation of liability).

[59] OpenAI, Service Terms (API and Enterprise output indemnities).

Insurance documents and placement evidence

[60] Hiscox. Professional indemnity insurance for technology companies. UK summary 22418, PS-PROF-UK-TEC(2), pp. 1–2.

[61] Hiscox, Management liability: Employment practices wording (UK), specimen 6758.

[62] Coalition. Broad cyber coverage designed for digital risk. UK coverage overview, funds transfer fraud and systems failure sections.

[63] Coalition (2026). Coalition unveils new suite of AI coverage endorsements. UK announcement, 1 December.

[64] Testudo, Generative AI Liability Insurance for Businesses.

[65] Testudo. Licenses.

[66] Daniels, R. (2026). Building safer lawyer agents. Crosby, 9 November. Buyer account of placement.

[67] Armilla AI. AI liability insurance.

[68] Munich Re, aiSure™ More AI Opportunity. Less AI Risk.

[69] Munich Re, Insure AI – Frequently Asked Questions.

[70] Relm Insurance. Relm Insurance launches AI liability solutions to address emerging risks in the AI ecosystem.

[71] Cowbell (2026). Cowbell launches standalone AI liability insurance for US SMEs. 10 November.

[72] Redberry (2026). SAILL: Scheduled Artificial Intelligence Limited Liability. Launch announcement, 7 December.